\pdfoutput=1
\documentclass[10pt,twocolumn,letterpaper]{article}
\usepackage[T1]{fontenc}
\usepackage[pagenumbers]{cvpr}
\usepackage{microtype}
\usepackage{multirow}
\usepackage{colortbl}
\usepackage{pifont}
\usepackage{array}

\makeatletter
\@ifpackageloaded{lineno}{%
  \AtBeginEnvironment{table}{\nolinenumbers}%
  \AtBeginEnvironment{table*}{\nolinenumbers}%
  \AtBeginEnvironment{figure}{\nolinenumbers}%
  \AtBeginEnvironment{figure*}{\nolinenumbers}%
}{}
\makeatother

\graphicspath{{figures/}}

\newcommand{\sys}{{\normalfont\scshape EnterCity}\xspace}
\newcommand{\hostbim}{HostBIM\xspace}
\newcommand{\parttex}{PartTex\xspace}

\definecolor{bestbg}{HTML}{F0F0F0}
\definecolor{secbg}{HTML}{EEF5F8}
\definecolor{rowgray}{HTML}{F7F9FB}
\newcommand{\best}[1]{\textbf{#1}}
\newcommand{\secbest}[1]{\underline{#1}}

\setlist[itemize]{leftmargin=1.15em,itemsep=1pt,topsep=2pt,parsep=0pt}
\setlist[enumerate]{leftmargin=1.35em,itemsep=1pt,topsep=2pt,parsep=0pt}
\renewcommand{\paragraph}[1]{\vspace{0.25em}\noindent\textbf{#1.}}

\definecolor{cvprblue}{rgb}{0.21,0.49,0.74}
\usepackage[pagebackref,breaklinks,colorlinks,allcolors=cvprblue]{hyperref}
\usepackage{url}

\newcommand{\EnterCityTitle}{\textsc{EnterCity}: Observation-Grounded Generation of Enterable Cities\\with Shared BIM Interfaces}
\newcommand{\EnterCityPlainTitle}{EnterCity: Observation-Grounded Generation of Enterable Cities with Shared BIM Interfaces}
\newcommand{\EnterCityVersionNote}{%
  \par\smallskip
  {\normalfont\small\itshape Main paper only. References to supplementary material follow its original numbering.\par}%
}

\newcommand{\EnterCityArxivAuthorBlock}{%
  \parbox{0.94\textwidth}{\centering
    \textbf{Jiahui Sun\textsuperscript{1,2},
      Ran Bi\textsuperscript{1},
      Yifei Liu\textsuperscript{2},
      Xiaolong Zhou\textsuperscript{3}}\\[0.35em]
    \textbf{Yuanqi Li\textsuperscript{1},
      Shaofeng Zhang\textsuperscript{4},
      Lei Yang\textsuperscript{5}}\\[0.35em]
    \textbf{Yanwen Guo\textsuperscript{1,\textdagger},
      Zhihang Zhong\textsuperscript{3,\textdagger},
      Hongjie Zhang\textsuperscript{2,\textdagger}}\\[0.65em]
    {\normalfont\small
      \textsuperscript{1}Nanjing University\quad
      \textsuperscript{2}Shanghai Artificial Intelligence Laboratory\quad
      \textsuperscript{3}Shanghai Jiao Tong University\\
      \textsuperscript{4}University of Science and Technology of China\quad
      \textsuperscript{5}SenseTime\\[0.55em]
      \textsuperscript{\textdagger}Co-corresponding authors.}\EnterCityVersionNote%
  }%
}
\newcommand{\EnterCityArxivAuthorMetadata}{Jiahui Sun, Ran Bi, Yifei Liu, Xiaolong Zhou, Yuanqi Li, Shaofeng Zhang, Lei Yang, Yanwen Guo, Zhihang Zhong, Hongjie Zhang}

\title{\EnterCityTitle}
\author{\EnterCityArxivAuthorBlock}
\hypersetup{pdftitle={\EnterCityPlainTitle},pdfauthor={\EnterCityArxivAuthorMetadata}}

\begin{document}

\twocolumn[{%
\renewcommand\twocolumn[1][]{#1}%
\vspace{-1.4em}
\maketitle
\vspace{-2.0em}
\begin{center}
    \includegraphics[width=0.96\textwidth]{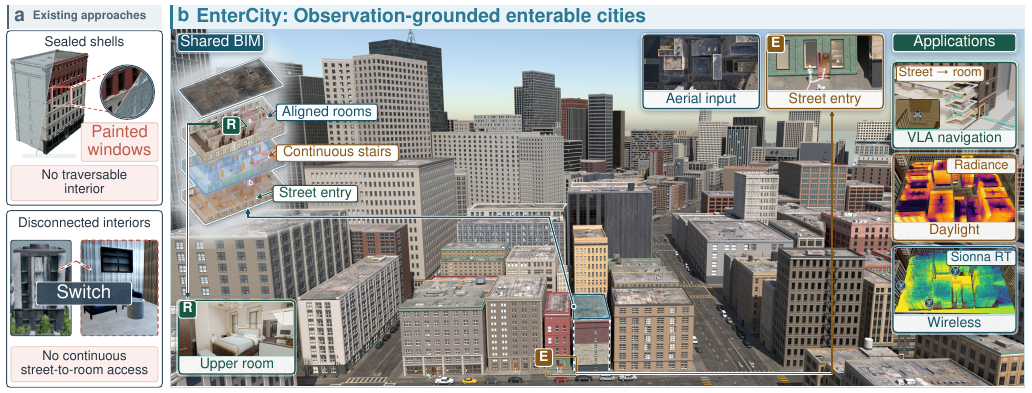}
    \vspace{-0.5em}
    \captionof{figure}{\textbf{\sys: Observation-grounded generation of enterable cities with shared BIM interfaces.}
    \textbf{(a) Existing approaches:} examples of sealed shells (TRELLIS.2~\cite{xiang2025trellis2}) and disconnected interiors (HoloWorld~\cite{huang2026holoworld}), without continuous street-to-room access.
    \textbf{(b) \sys (Ours):} from sparse aerial views, a shared BIM shell aligns real openings and floor levels, connecting street entrances (\textbf{E}) to upper-floor rooms (\textbf{R}) through continuous stairs and supporting cross-boundary VLA navigation and physical simulations of daylight and wireless propagation.}
    \label{fig:teaser}
    \vspace{0.2em}
\end{center}%
}]

\begin{abstract}
Existing 3D city generators typically produce sealed shells, while indoor methods generate isolated rooms or rely on scene switching. Consequently, these methods struggle to support continuous navigation and physical simulation across indoor--outdoor boundaries. We present \sys, the first framework to generate physically enterable multi-floor cities from sparse aerial views. Its core is a shared programmatic \textbf{Building Information Modeling (BIM)} shell, whose watertight parts and real through-cut openings define facade geometry and material boundaries outwardly and constrain interiors inwardly. To prevent part interpenetration and uncut openings, \textbf{host-constrained shell synthesis (\hostbim)} introduces a domain-specific language (DSL) through which a VLM writes structured architectural shape programs in host-surface coordinates, compiled with exact Boolean operations and feedback checks. To suppress baked shadows and physically inconsistent material predictions, \textbf{structure-preserving decoupled appearance (\parttex)} synthesizes base color, reflectance, and window detail at their respective sharing granularities while preserving shell geometry. Finally, interiors grow from the outside in, aligning lobbies with verified entrances, placing slabs between window rows, and connecting floors through shared stairs. Across synthetic \emph{CS-Aerial} and real-world \emph{UrbanScene3D} (723 buildings), \sys leads all city-level visual metrics against six urban generation methods. The indoor--outdoor consistency pass rate reaches 95.0\% versus 0\%--3\% for unaligned or stitched baselines. Direct simulator import enables closed-loop cross-boundary VLA navigation, wireless propagation, and daylight simulation. Code and geometrically validated, textured BIM assets will be publicly released.
\end{abstract}

\section{Introduction}
\label{sec:intro}

Recent 3D urban generators synthesize expansive cityscapes from layouts, text, or aerial imagery~\cite{xie2024citydreamer,xie2025gaussiancity,wang2025urbanworld2,huang2025majutsucity,qian2026sat3dgen,sun2026citycode}, but compelling aerial views alone do not meet indoor needs: human activity occurs predominantly indoors~\cite{klepeis2001nhaps}, and embodied navigation must cross indoor--outdoor boundaries~\cite{wu2026navverse,shu2026i2o2inav}. Yet generated buildings often remain \emph{sealed shells} with painted doors and windows, unable to support continuous entry or accurate simulation of cross-boundary light and radio propagation (\cref{fig:teaser}). We study \textbf{observation-grounded enterable city generation}: synthesizing metric 3D cities from sparse calibrated aerial views, with observation-consistent exteriors and real openings connecting streets to multi-floor interiors.

Connecting urban exteriors and multi-floor interiors requires more than combining two generators. Exterior methods use unstructured fields~\cite{xie2025gaussiancity,xie2026citydreamer4d}, footprint-drifting assets~\cite{huang2025majutsucity,wang2025urbanworld2}, or solid obstacle boxes~\cite{wu2025metaurban,liu2026urbanverse,zhuang2025simworld}; indoor methods generate isolated rooms~\cite{deitke2022procthor,yang2024holodeck,raistrick2024infinigenindoors,che2026mansion} or connect single-floor spaces through scene switching~\cite{huang2026holoworld,zhou2026virtualcommunity} (\cref{fig:teaser}a). Generated independently, the two sides lack common door and window locations and floor elevations, causing indoor--outdoor geometric and physical inconsistencies: slabs intersect exterior windows, post-hoc stitching damages facades or obstructs street-to-interior access, and shells without real openings or differentiated materials cannot correctly support daylight and wireless propagation simulation.

\begin{figure*}[t]
\centering
\includegraphics[width=0.96\textwidth]{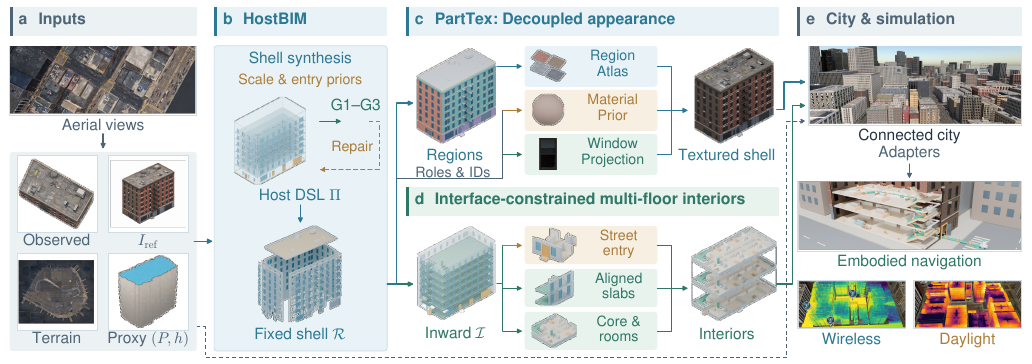}
\vspace{-0.4em}
\caption{\textbf{Overview of \sys.}
\textbf{(a)} Preprocessing extracts metric building proxies and completes appearance references from aerial views.
\textbf{(b)} \hostbim writes and compiles a structured program into a fixed, watertight BIM shell with real openings (\cref{sec:bim}).
\textbf{(c)} \parttex textures the fixed shell part by part without changing geometry (\cref{sec:appearance}).
\textbf{(d)} Interiors are generated inside the shell's openings and floor levels (\cref{sec:interior}).
\textbf{(e)} Buildings are assembled into a connected city and exported to simulators (\cref{sec:assembly}).}
\label{fig:overview}
\end{figure*}

To resolve this inconsistency by construction, \sys represents each building as a compilable \textbf{programmatic Building Information Modeling (BIM) model}. Semantically labeled watertight 3D solids and real openings form a \textbf{two-sided shared structural interface} (\cref{fig:overview}): outwardly, it defines observation-consistent facade geometry and material boundaries; inwardly, the same door and window layout and floor elevations constrain interior generation, grounding exteriors and interiors in a unified 3D structure.

Generating this representation from sparse observations requires both geometric validity and appearance fidelity. Geometrically, independently generated parts struggle to satisfy spatial constraints and entrance traversability simultaneously. We propose \textbf{host-constrained programmatic shell synthesis (\hostbim)}, whose domain-specific language (DSL) combines typed host dependencies, shared shape parameters, and host-local instance layouts to constrain 3D construction. Combined with observed footprints, architectural priors, and compiler feedback, this produces watertight, enterable 3D shells. For appearance, monolithic texturing~\cite{hunyuan3d2025hunyuan3d,zhang2025ultratex} can conflate lighting with materials and overlook material differences across parts. We propose \textbf{structure-preserving decoupled appearance synthesis (\parttex)}, which exploits the respective sharing patterns of base color, reflectance, and window detail across visual regions, material classes, and window instances, achieving higher visual fidelity and \emph{physically plausible} materials while preserving geometry.

Within the fixed shell, door and window layouts and floor elevations constrain interior partitions, while stairs connect floors, preserving indoor--outdoor alignment and continuous street-to-room access across floors. Our contributions are threefold:
\begin{itemize}
    \item \textbf{Task and shared BIM model interface.} To the best of our knowledge, \sys is the first 3D city generation framework to produce \emph{physically enterable cities}, and introduces compilable \emph{programmatic BIM models} into urban generation---unifying observed exteriors and connected multi-floor interiors through a two-sided shared structural interface.
    \item \textbf{Structurally valid and visually faithful building synthesis.} We propose \hostbim, which combines typed host dependencies, shared shape parameters, and host-local layouts with compiler feedback to generate watertight, enterable shells, and \parttex, which decouples base color, reflectance, and window detail at their respective sharing granularities to improve visual fidelity and the physical plausibility of materials while preserving geometry.
    \item \textbf{City-scale realism, structural correctness, and cross-boundary applications.} On \emph{CS-Aerial} (547 buildings, 6,642 floors) and \emph{UrbanScene3D} (176 buildings), \sys leads all city-level visual metrics against six urban generators. Building-level checks yield 99.0\% walkable entrances and 95.0\% indoor--outdoor consistency (vs.\ 0\%--3\% for baselines). Autonomous closed-loop VLA evaluations demonstrate that the generated assets support street-to-room and multi-floor navigation, complemented by wireless propagation and daylight simulations. We will release geometrically validated, textured BIM assets.
\end{itemize}

\section{Related work}
\label{sec:related}

\paragraph{3D urban generation and reconstruction}
Compositional neural fields and 3D Gaussian splatting synthesize unbounded city views from 2D layouts~\cite{xie2024citydreamer,xie2025gaussiancity,xie2026citydreamer4d}, while procedural and agentic pipelines assemble city blocks from rules or retrieved 3D assets~\cite{zhang2024cityx,deng2024citycraft,liu2026citygenagent,huang2025majutsucity}. Recent geography-grounded methods further condition on satellite or aerial imagery and maps~\cite{shang2024urbanworld,wang2025urbanworld2,hua2025sat2city,hua2026sat2cityv2,qian2026sat2densitypp,qian2026sat3dgen,yao2025magiccity,sun2026citycode}. Although 3D city schemas envision multi-level exterior--interior semantics~\cite{biljecki2015applications,kutzner2020citygml3}, generative urban models still stop at sealed exterior fields, monolithic meshes, or solid massings without semantic 3D parts, through-cut openings, or interiors.

\paragraph{Indoor generation and urban simulation environments}
Procedural and LLM-driven indoor generators~\cite{deitke2022procthor,yang2024holodeck,raistrick2024infinigenindoors,che2026mansion} synthesize rich room layouts in isolation without surrounding streets or observed building shells, while text-driven world generation such as HoloWorld~\cite{huang2026holoworld} pairs imagined street blocks with single-floor rooms via scene switching. Meanwhile, urban simulation platforms~\cite{wu2025metaurban,wu2025urbansim,zhuang2025simworld,liu2026urbanverse} and cross-boundary navigation studies~\cite{cheng2024navila,wei2025streamvln,zhou2026virtualcommunity,wu2026navverse,shu2026i2o2inav} highlight the demand for continuous street-to-interior spaces. \sys instead generates observation-grounded exteriors and multi-floor interiors in a shared coordinate frame.

\paragraph{Programmatic 3D building modeling and mesh texturing}
Shape grammars~\cite{muller2006procedural} and code-based scene generators~\cite{avetisyan2024scenescript,mao2025spatiallm,wang2026scenecode} represent structured 3D layouts as compact programs; for individual buildings, Text2BIM~\cite{du2024text2bim} generates untextured BIM solids from text, and ShellMaker~\cite{xu2026shellmaker} wraps given indoor scaffolds with retrieved materials. Extending programmatic BIM synthesis to city-scale urban generation requires jointly satisfying observed footprints, urban clearances, and realistic facade appearance, where monolithic multi-view diffusion texturing~\cite{hunyuan3d2025hunyuan3d,zhang2025ultratex} bakes directional shadows and corrupts specular glass.

\section{Method}
\label{sec:method}

\subsection{Task formulation and shared BIM interface}
\label{sec:formulation}

Given sparse calibrated aerial RGB views, we follow CityCode~\cite{sun2026citycode} to extract footprints $P\subset\mathbb{R}^2$, heights $h>0$, and scene layout through instance segmentation and metric depth estimation. The resulting 2.5D building proxies and source observations guide appearance completion, yielding references $I_{\mathrm{ref}}$ (Supp.~Sec.~B; \cref{fig:overview}a). Recovered metric structure and visible appearance evidence anchor city generation, while the shared shell propagates these observation-derived structural constraints to interiors.

Instead of generating an unstructured exterior mesh, \sys models each building directly as a compilable programmatic BIM model (\cref{fig:overview}b). In 3D geometric terms, a compiled shell is a hierarchical part graph $\mathcal{R} = (\mathcal{V}, \mathcal{H})$, where nodes $\mathcal{V}$ are watertight manifold 3D part solids (walls, roofs, doors, window frames, and glass panes) with persistent semantic IDs, and directed edges $\mathcal{H}$ link each part to the host surface it is attached to (\eg, a window to its wall). Once verified, all 3D vertices and IDs in $\mathcal{R}$ remain \emph{fixed} as a two-sided hub:
\begin{enumerate}
    \item \textbf{Outward appearance interface (\cref{sec:appearance}):} Every exterior part exposes pre-separated wall/roof, frame, and glass sub-meshes with semantic IDs for PBR texturing without altering 3D geometry.
    \item \textbf{Inward geometric interface (\cref{sec:interior}):} The shell exports a boundary contract $\mathcal{I}$ comprising verified street doorways, 3D window keep-out boxes (preventing slabs or walls from blocking glazing), solid wall strips between window rows (valid slab height intervals), and the inner wall boundary. Multi-floor interiors are generated strictly within $\mathcal{I}$ without modifying exterior faces.
\end{enumerate}
Anchoring both outward appearance and inward interiors on the same fixed 3D part solids guarantees structural, geometric, and physical consistency across the indoor--outdoor boundary by construction.

\subsection{Host-constrained programmatic shell synthesis}
\label{sec:bim}

\begin{figure}[t]
\centering
\includegraphics[width=0.95\columnwidth]{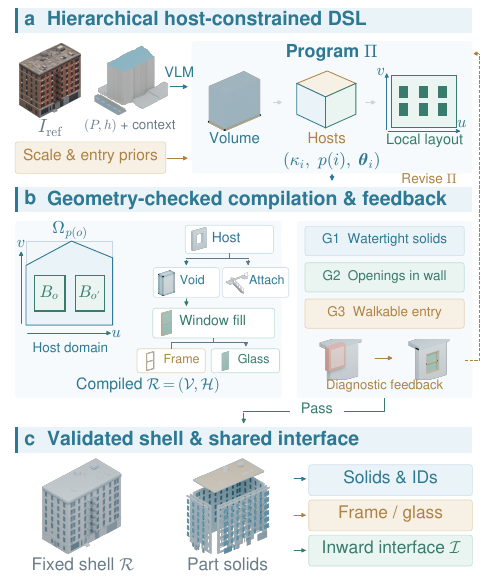}
\vspace{-0.1em}
\caption{\textbf{Host-constrained shell synthesis (\hostbim).}
\textbf{(a)} A VLM writes a program $\Pi$ that places each part in the 2D coordinates of its host surface, guided by scale and entry priors.
\textbf{(b)} The compiler cuts openings with Boolean operations and checks G1--G3; failures are returned to the VLM to revise $\Pi$.
\textbf{(c)} The fixed shell exports solids with IDs, frame/glass meshes (\cref{sec:appearance}), and openings and floor levels (\cref{sec:interior}).}
\label{fig:bim}
\end{figure}

Free-form 3D modeling code often produces interpenetrating solids, uncut openings, and blocked entrances. \hostbim addresses these failures through a hierarchical host-constrained DSL, observation-grounded architectural priors, and geometry-checked compilation (\cref{fig:bim}; comparison in \cref{fig:ablation}a).

\paragraph{Hierarchical host-constrained DSL}
Metric volumes induce wall/roof hosts, with typed, acyclic dependencies defining the construction hierarchy (\cref{fig:bim}a). Each declaration in $\Pi$ specifies semantic category $\kappa_i$, host $p(i)$, and local parameters $\boldsymbol{\theta}_i$. For repeated facade components, these factor into shape parameters $\boldsymbol{\alpha}_{t(i)}$ shared by reusable type $t(i)$ and instance placement $\boldsymbol{\ell}_i=(u_i,v_i)$:
\begin{equation}
    \boldsymbol{\theta}_i=(\boldsymbol{\alpha}_{t(i)},\boldsymbol{\ell}_i),\quad
    S_i=T_{p(i)}L(\boldsymbol{\ell}_i)G_{\kappa_i}(\boldsymbol{\alpha}_{t(i)}).
    \label{eq:host_instance}
\end{equation}
Here, $G_{\kappa_i}$ constructs local geometry, $L$ applies local translation, and $T_{p(i)}$ maps it to building coordinates, yielding instance geometry $S_i$. Reusable types share dimensions and profiles beyond semantic categories. The compiler rejects conflicting parameters within a type and expands row/column lists into Cartesian-product instances. This enforces shape consistency while deriving global poses from host-local layouts; opening containment and exclusion become 2D checks. DSL details and examples appear in Supp.~Sec.~C.

\paragraph{Observation-grounded architectural priors}
The VLM synthesizes $\Pi$ using facade repetition and proportions in $I_{\text{ref}}$ to guide shared shape parameters and local layouts. Footprint $P$ and height $h$ supply metric scale; architectural priors constrain floor heights and entrance dimensions. Repetition is reconciled with metric height, and inferred entrances are restricted to ground level on street-facing hosts identified from road context.

\paragraph{Geometry-checked compilation and feedback}
Local parameters can still violate host boundaries or obstruct access. The compiler expands $\Pi$ into $\mathcal{R}$ in host-dependency order (\cref{fig:bim}b). Each opening declaration couples a through-cut void and filling components through shared profile/placement parameters, exact Boolean cuts, and host--void--fill relations. It checks:
\begin{itemize}
    \item \textbf{G1 (Watertight solids):} every part in $\mathcal{V}$ is a closed, non-self-intersecting manifold with positive volume.
    \item \textbf{G2 (Openings in wall):} the exposed host domain $\Omega_{p(o)}$ excludes roof thickness and other-volume overlaps. Opening parameters $\boldsymbol{\theta}_o$ determine a 2D box $B_o$ satisfying
    \begin{equation}
        B_o \subseteq \Omega_{p(o)}, \quad \operatorname{int}(B_o \cap B_{o'}) = \emptyset,
        \label{eq:inhost}
    \end{equation}
    for distinct openings $o,o'$ on the same host, where $\operatorname{int}$ denotes 2D interior. These conditions define the feasible local parameter domain.
    \item \textbf{G3 (Walkable entry):} each ground-level volume has at least one street-facing door at ground level that is cut through the wall and not blocked by a neighboring footprint (thresholds in Supp.~Sec.~C).
\end{itemize}
Failed checks return part IDs and geometric diagnostics for VLM revision and recompilation. Verified shells export to \texttt{IFC4}/\texttt{GLB} with semantic IDs, separated sub-meshes, and the inward interface $\mathcal{I}$ (\cref{fig:bim}c).

\subsection{Structure-preserving decoupled appearance}
\label{sec:appearance}

\begin{figure}[t]
\centering
\includegraphics[width=0.95\columnwidth]{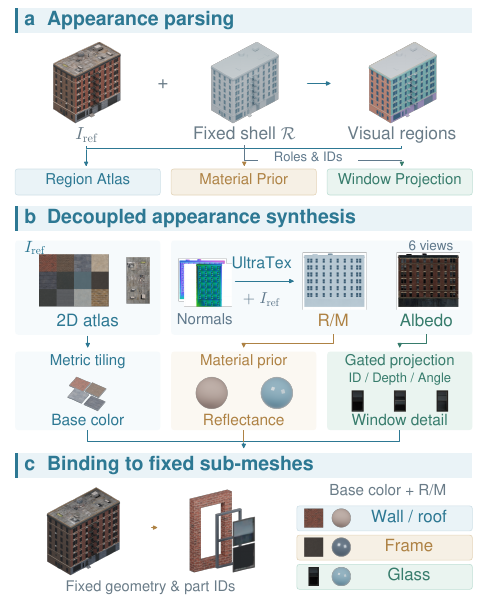}
\vspace{-0.1em}
\caption{\textbf{Structure-preserving decoupled appearance (\parttex).}
\textbf{(a)}~Parse visual regions, material groups, and window instances.
\textbf{(b)}~Synthesize region-level base color, material-level reflectance, and per-window detail.
\textbf{(c)}~Bind attributes to fixed part meshes.}
\label{fig:appearance}
\end{figure}

Building appearance combines attributes shared across surfaces with instance-specific variation. Texturing an undifferentiated mesh with multi-view diffusion~\cite{hunyuan3d2025hunyuan3d,zhang2025ultratex} risks baking shadows into walls, bleeding colors across parts, and assigning physically inconsistent material properties, such as treating dielectric glass as metal. \parttex uses the fixed part structure $\mathcal{R}$ to model base color, reflectance, and window detail at the visual-region, material-group, and instance levels, respectively, preserving shared attributes without suppressing instance variation (\cref{fig:appearance}; comparison in \cref{fig:ablation}b).

\paragraph{Appearance parsing}
A VLM assigns opaque surfaces to visual regions from $I_{\text{ref}}$, with coplanar subdivision at region boundaries preserving the geometric surface and part IDs. BIM roles define four material groups (\texttt{wall}, \texttt{roof}, \texttt{metal}, \texttt{glass}); thickness separates glass from frames, and persistent IDs identify window instances. Regions and material groups need not correspond one-to-one: differently colored regions can share reflectance, while a region spanning multiple parts shares a texture; window-specific content remains separate. For atlas-covered opaque surfaces and window glass, the color/reflectance pair $\mathcal{A}(\mathbf{x})=(\mathbf{a}(\mathbf{x}),\mathbf{q}(\mathbf{x}))$ is
\begin{equation}
    \mathcal{A}(\mathbf{x}) =
    \begin{cases}
        (A_r(\mathbf{u}),\mathbf{q}_m), & \text{opaque},\\
        (W_w(\mathbf{u}_w),\mathbf{q}^{\mathrm{prior}}_w), & \text{glass}.
    \end{cases}
    \label{eq:appearance_factorization}
\end{equation}
Here $r,m,w$ index the point's region, material group, and window; $\mathbf{u},\mathbf{u}_w$ are region-mapping and window-local texture coordinates. $A_r$ is a region-shared texture, $\mathbf{q}_m=(R_m,M_m)$ gives group roughness and metallicity, and $W_w$ retains instance-specific appearance. Glass uses a separate prior $\mathbf{q}^{\mathrm{prior}}_w$.

\paragraph{Region atlas for base color}
A 2D image generator conditioned on $I_{\text{ref}}$ synthesizes fronto-parallel material swatches and a full-span roof chart. Each region shares a metrically mapped swatch across its surfaces. Metric mapping maintains texture scale, while sharing across orientations suppresses reference-image shadow baking.

\paragraph{Material prior for reflectance}
BIM roles specify material classes but not building-specific surface finish. UltraTex~\cite{zhang2025ultratex} predicts six-view albedo and R/M maps through separate branches sharing the reference and shell-normal conditions. Rasterizing the visible shell with its BIM material labels defines group masks independently of generated colors. Eroding these masks excludes boundary pixels susceptible to cross-material mixing, yielding valid pixels $D_{c,m}$ for group $m$ in view $c$. We pool all supported pixels across views:
\begin{equation}
    \widetilde{\mathbf{q}}_m = \operatorname{median}_{(c,\mathbf{p}):\,\mathbf{p}\in D_{c,m}}\widehat{\mathbf{q}}_c(\mathbf{p}),
    \label{eq:material_pooling}
\end{equation}
where $\widehat{\mathbf{q}}_c(\mathbf{p})$ is the predicted R/M pair; the channel-wise median reduces prediction noise. Material checks convert these estimates to $\mathbf{q}_m$, shared across color regions: failed non-glass predictions are retried, then remaining wall/roof violations receive matte, non-metallic corrections. Glass uses prescribed $\mathbf{q}^{\mathrm{prior}}_w$ with $M=0$ and $R\in[0.05,0.15]$, rather than inferring material properties from reflections (Supp.~Sec.~D).

\paragraph{Window projection for per-window detail}
Uniform atlas colors cannot capture differences in curtains, blinds, and dark rooms. Each window's surface defines a local chart for $W_w$. We fuse generated six-view albedo samples after part-identity, depth-consistency, and viewing-angle checks, weighted by $(\mathbf{n}^\top\mathbf{v}_c)^4$, where $\mathbf{n}$ is the surface normal and $\mathbf{v}_c$ the point-to-camera direction. Glass retains spatial detail; frames receive their median sampled color and retain group reflectance. Low coverage falls back to same-role windows, preferring the same facade, then to the atlas (Supp.~Sec.~D).

\paragraph{Binding to fixed sub-meshes}
Binding preserves part IDs and material boundaries in $\mathcal{R}$ (\cref{fig:appearance}c), with material reuse reducing asset size. Window textures encode reference-conditioned appearance; adapters switch glass to transmissive materials for see-through views and daylight simulation without changing geometry (\cref{sec:assembly}).

\begin{figure*}[t]
\centering
\includegraphics[width=0.99\textwidth]{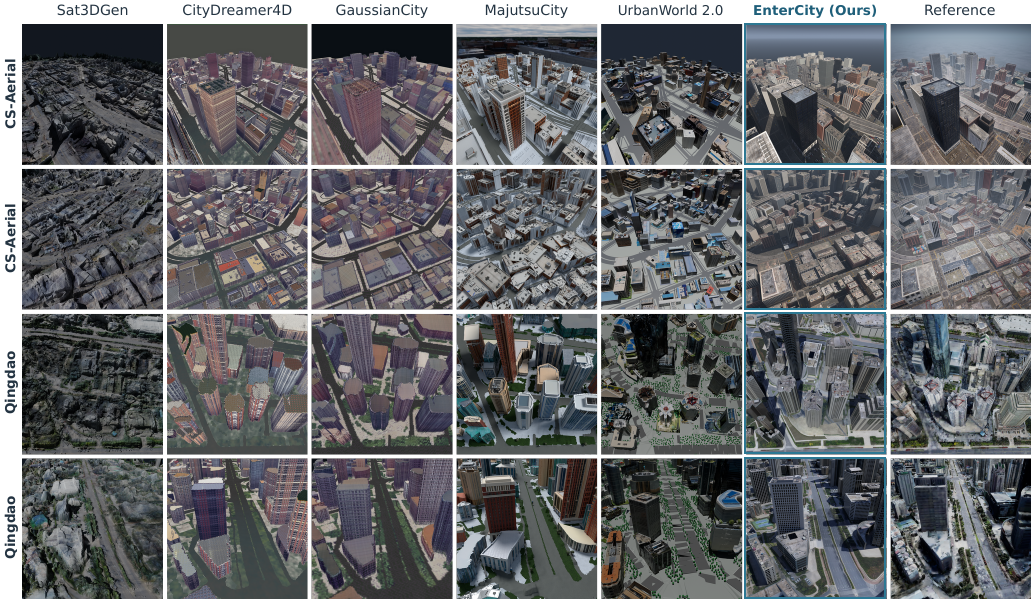}
\vspace{-0.4em}
\caption{\textbf{Qualitative comparison on synthetic (\emph{CS-Aerial}) and real-world (\emph{UrbanScene3D Qingdao}) cities.} Volumetric/3DGS baselines~\cite{xie2025gaussiancity,xie2026citydreamer4d} blur facades under oblique views; satellite-to-mesh Sat3DGen~\cite{qian2026sat3dgen} yields melted geometry; asset-based pipelines~\cite{wang2025urbanworld2,huang2025majutsucity} drift from irregular footprints. \sys builds footprint-faithful buildings with recessed 3D windows and relightable materials.}
\label{fig:qualitative}
\end{figure*}

\subsection{Interface-constrained multi-floor interiors}
\label{sec:interior}

Inside the fixed inward interface $\mathcal{I}$, a seeded, model-free rule-and-constraint generator uses BIM window layouts and verified entrances as geometric priors for multi-floor interiors (\cref{fig:overview}d; comparison in \cref{fig:ablation}c; details in Supp.~Sec.~E):
(1)~\textbf{Window-constrained partitioning:} floors follow window rhythms, partitions align with solid wall regions, and local setbacks resolve opening conflicts;
(2)~\textbf{Entry-anchored layout:} verified entrances anchor ground-floor lobbies and outdoor connections. A shared stair/elevator core and corridors organize typed rooms into continuous street-to-room paths. These shared constraints unify indoor--outdoor geometry and circulation while preserving exterior faces;
(3)~\textbf{Constrained furnishing:} style-card furniture programs are placed by beam search under containment, door-sweep, and clearance constraints with metric HSSD~\cite{khanna2024hssd} and 3D-FUTURE~\cite{fu20213dfuture} models, followed by room-reachability checks.

\subsection{City assembly and cross-boundary adaptation}
\label{sec:assembly}

A linear program adjusts per-building XY scale and translation within original footprint constraints to resolve inter-building overlaps and maintain clearance; each shell and its interior share the same transform (\cref{fig:overview}e). The ground surface is derived from the observations (recovered 3D terrain or a procedural plane with recovered ground textures, depending on the scene), and street furniture follows curb spacing and clearance rules (Supp.~Sec.~F). Lightweight adapters export collision geometry, navigation meshes, and textured assets to Habitat-Sim~\cite{savva2019habitat}, and assign radio-propagation and optical parameters to Sionna RT~\cite{hoydis2022sionna} and Radiance~\cite{ward1994radiance}, respectively, from part semantics, thicknesses, and material properties. Detailed settings are provided in Supp.~Sec.~G.

\section{Experiments}
\label{sec:experiments}

\Cref{sec:exp_visual} evaluates city-level visual quality; \cref{sec:exp_shell_app} compares each module against external alternatives and ablates its components; \cref{sec:exp_downstream} tests downstream use.

\begin{table*}[t]
\centering
\caption{\textbf{City-level visual quality on synthetic (\emph{CS-Aerial}, 1,000 views) and real-world (\emph{UrbanScene3D Qingdao}, 68 held-out views) scenes.} VLM preferences report position-swapped (\texttt{A/B} and \texttt{B/A}) blind pairwise win rates via \texttt{GLM-5.3-Flash} across 300 stratified views (CS-Aerial) and all 68 views (Qingdao). \textbf{Bold} / \underline{underline}: best / second best; shaded rows: ours.}
\label{tab:city_visual}
\resizebox{\textwidth}{!}{%
\setlength{\tabcolsep}{6.0pt}
\renewcommand{\arraystretch}{1.0}
\begin{tabular}{llccccccc}
\toprule
\textbf{Benchmark} & \textbf{Method} & \textbf{PSNR (dB)} $\uparrow$ & \textbf{SSIM} $\uparrow$ & \textbf{LPIPS} $\downarrow$ & \textbf{FID} $\downarrow$ & \textbf{KID ($\times 10^3$)} $\downarrow$ & \textbf{VLM Vis.\ Pref.\ (\%)} $\uparrow$ & \textbf{VLM GT-Cond.\ (\%)} $\uparrow$ \\
\midrule
 & GaussianCity~\cite{xie2025gaussiancity} & 11.21 & 0.352 & 0.553 & 128.45 & 83.98 & 47.94 & 56.76 \\
 & CityDreamer4D~\cite{xie2026citydreamer4d} & 10.91 & 0.308 & 0.534 & 133.71 & 87.14 & 60.50 & 69.30 \\
 & Sat2Density++~\cite{qian2026sat2densitypp} & 11.57 & 0.352 & 0.579 & 235.71 & 196.04 & 5.68 & 7.77 \\
 & Sat3DGen~\cite{qian2026sat3dgen} & 11.79 & 0.333 & 0.584 & 235.74 & 190.87 & 13.79 & 12.37 \\
 & UrbanWorld 2.0~\cite{wang2025urbanworld2} & 11.58 & \secbest{0.360} & 0.553 & 148.80 & 109.23 & 57.46 & 37.60 \\
 & MajutsuCity~\cite{huang2025majutsucity} & \secbest{11.85} & 0.357 & \secbest{0.523} & \secbest{126.61} & \secbest{81.98} & \secbest{66.44} & \secbest{79.85} \\
\rowcolor{bestbg}\multirow{-7}{*}{\shortstack[l]{\textbf{CS-Aerial}\\\scriptsize(547 bldgs,\\\scriptsize 6,642 floors,\\\scriptsize 1,000 views)}}
 & \textbf{\sys (Ours)} & \best{15.74} & \best{0.521} & \best{0.409} & \best{74.76} & \best{32.55} & \best{98.38} & \best{86.25} \\
\midrule
 & GaussianCity~\cite{xie2025gaussiancity} & 9.05 & 0.216 & 0.652 & 284.34 & 250.68 & 42.28 & 35.29 \\
 & CityDreamer4D~\cite{xie2026citydreamer4d} & \secbest{10.94} & 0.304 & 0.622 & 266.70 & 221.17 & 49.75 & 33.33 \\
 & Sat2Density++~\cite{qian2026sat2densitypp} & 9.00 & 0.207 & 0.566 & 214.78 & 149.05 & 1.47 & 40.56 \\
 & Sat3DGen~\cite{qian2026sat3dgen} & 10.04 & 0.238 & \secbest{0.549} & \secbest{191.36} & \secbest{107.28} & 18.38 & \secbest{56.50} \\
 & UrbanWorld 2.0~\cite{wang2025urbanworld2} & 9.20 & 0.195 & 0.587 & 245.44 & 195.98 & 61.40 & 49.88 \\
 & MajutsuCity~\cite{huang2025majutsucity} & 9.93 & \secbest{0.311} & 0.617 & 276.58 & 208.65 & \secbest{76.96} & 35.05 \\
\rowcolor{bestbg}\multirow{-7}{*}{\shortstack[l]{\textbf{UrbanScene3D}\\\textbf{Qingdao}\\\scriptsize(Real aerial,\\\scriptsize 176 bldgs,\\\scriptsize 68 held-out views)}}
 & \textbf{\sys (Ours)} & \best{12.44} & \best{0.402} & \best{0.457} & \best{183.41} & \best{97.93} & \best{99.75} & \best{99.39} \\
\bottomrule
\end{tabular}%
}
\end{table*}

\subsection{Experimental setup}
\label{sec:exp_setup}

\paragraph{Evaluation scenes}
We evaluate on synthetic and real urban scenes: CS-Aerial, derived from Unreal Engine City Sample~\cite{epic2022citysample}, covers approximately 2.79\,km$^2$ of sampled area and contains 547 generated buildings; UrbanScene3D Qingdao Square~\cite{lin2022urbanscene3d} is a real coastal district whose source scene spans approximately 1.1\,km$^2$. UrbanScene3D scenes used to train or validate upstream structure extraction are excluded from city-generation evaluation.
Full-city views evaluate visual realism (\cref{sec:exp_visual}); 100 buildings randomly sampled from all generated CS-Aerial buildings are used for module comparisons and ablations (\cref{sec:exp_shell_app}); and generated multi-building districts are integrated into Habitat-Sim~\cite{savva2019habitat}, Sionna RT~\cite{hoydis2022sionna}, and Radiance~\cite{ward1994radiance} to assess downstream usability in embodied and physical simulation (\cref{sec:exp_downstream}).

We adapt each baseline's input interface to the target scenes. Sat3DGen~\cite{qian2026sat3dgen} and Sat2Density++~\cite{qian2026sat2densitypp} share our regional aerial RGB observations. GaussianCity~\cite{xie2025gaussiancity}, CityDreamer4D~\cite{xie2026citydreamer4d}, MajutsuCity~\cite{huang2025majutsucity}, and UrbanWorld~2.0~\cite{wang2025urbanworld2} use GT-derived structure on CS-Aerial and shared predicted layouts and heights on UrbanScene3D. UrbanWorld~2.0 also shares our source aerial building crops for appearance conditioning.

\paragraph{Implementation and scalability}
We use \texttt{gpt-6.1-sol} for shape-program authoring and appearance-region parsing, an OpenCascade/IfcOpenShell solid compiler, an open-source 2D image generator and OpenAI's image-generation tool for base-color atlases, and normal-conditioned 6-view UltraTex~\cite{zhang2025ultratex}. Valid shell delivery rates reach 99.8\% on the unfiltered CS-Aerial batch and 100.0\% on Qingdao.

\subsection{City-scale visual quality}
\label{sec:exp_visual}

City-level metrics include PSNR, SSIM~\cite{wang2004ssim}, LPIPS~\cite{zhang2018perceptual}, FID~\cite{heusel2017fid}, KID~\cite{binkowski2018kid}, and blind VLM pairwise preferences. All methods are evaluated with the same cameras, image resolution, and metric implementations, using default lighting.

As shown in \cref{fig:qualitative} and \cref{tab:city_visual}, \sys ranks \textbf{first on all seven metrics across both synthetic and real cities}. On \emph{CS-Aerial}, \sys improves PSNR by +3.89~dB over the strongest baseline, cuts FID by 41.0\% and KID by 60.3\%, and dominates blind VLM pairwise preferences. On real-world \emph{UrbanScene3D Qingdao}, where irregular coastal footprints challenge layout-based baselines, \sys still leads by +1.50~dB PSNR while winning over 99\% of blind visual and reference-conditioned VLM comparisons.

\begin{table}[t]
\centering
\caption{\textbf{Core-module comparisons and ablations on 100 buildings.} Bold/underline: best/second best; shaded rows: ours. Full metric definitions and protocols are in Supp.~Secs.~A.1--A.3.}
\label{tab:modules}
\par\smallskip
{\footnotesize\raggedright \textbf{(a) Host-constrained shell synthesis (\hostbim).} Ablations share the VLM and input evidence; Blender without the DSL and one-shot DSL both omit feedback. \emph{Deliv.}: outputs passing method-specific mandatory checks (/100); \emph{Water./Over.}: watertight-part/interpenetrating surface-area fractions; \emph{Cut}: through-cut opening fraction; \emph{Obs.IoU}: silhouette IoU against real observations; \emph{Floor/Entry}: buildings with plausible floor heights/walkable street doors (/100).\par}
\resizebox{\columnwidth}{!}{%
\setlength{\tabcolsep}{2.6pt}
\renewcommand{\arraystretch}{1.02}
\begin{tabular}{lccccccc}
\toprule
\textbf{Method / Variant} & \textbf{Deliv.}$\uparrow$ & \textbf{Water.}$\uparrow$ & \textbf{Over.}$\downarrow$ & \textbf{Cut}$\uparrow$ & \textbf{Obs.IoU}$\uparrow$ & \textbf{Floor}$\uparrow$ & \textbf{Entry}$\uparrow$ \\
\midrule
TRELLIS.2~\cite{xiang2025trellis2} & \best{100} & 0.000 & n/a & n/a & 0.521 & n/a & n/a \\
Free-form Blender {\scriptsize(image only)} & 97 & 0.979 & 0.161 & 0.762 & 0.453 & 27 & 2 \\
\midrule
w/o host DSL {\scriptsize(one-shot Blender)} & 72 & 0.943 & 0.038 & \secbest{0.999} & 0.534 & \secbest{80} & 70 \\
w/o compile feedback {\scriptsize(one-shot DSL)} & 51 & \best{1.000} & \best{0.003} & 0.998 & 0.520 & 73 & \secbest{77} \\
w/o architectural priors & \secbest{99} & \best{1.000} & \secbest{0.004} & \best{1.000} & \best{0.543} & 31 & 29 \\
\rowcolor{bestbg}\textbf{\sys (Full)} & \best{100} & \best{1.000} & \best{0.003} & \secbest{0.999} & \secbest{0.537} & \best{95} & \best{99} \\
\bottomrule
\end{tabular}%
}
\par\smallskip
{\footnotesize\raggedright \textbf{(b) Structure-preserving decoupled appearance (\parttex), fixed shells.} \emph{Color Err.}: blockwise CIEDE2000 error to $I_{\text{ref}}$; \emph{Shade Gap}: cross-orientation albedo lightness gap for matched surface classes and heights; \emph{Non-Metal}: glass-area fraction with metallicity $\leq0.15$; \emph{Win. Var.}: window-brightness variation error to $I_{\text{ref}}$ (63 valid buildings); \emph{Size}: GLB size (MiB); \emph{VLM}: blind three-view pairwise win rate (\%, Claude Sonnet) among the five UltraTex-based variants; Hunyuan is outside this pool (---).\par}
\resizebox{\columnwidth}{!}{%
\setlength{\tabcolsep}{2.5pt}
\renewcommand{\arraystretch}{1.02}
\begin{tabular}{lcccccc}
\toprule
\textbf{Method / Variant} & \textbf{Color Err.}$\downarrow$ & \textbf{Shade Gap}$\downarrow$ & \textbf{Non-Metal}$\uparrow$ & \textbf{Win.\ Var.}$\downarrow$ & \textbf{Size}$\downarrow$ & \textbf{VLM}$\uparrow$ \\
\midrule
Hunyuan3D-Paint 2.1~\cite{hunyuan3d2025hunyuan3d} & 10.87 & 7.01 & \secbest{0.90} & 2.04 & 11.4 & --- \\
\midrule
w/o decoupling {\scriptsize(UltraTex~\cite{zhang2025ultratex})} & 11.57 & 6.21 & 0.24 & 2.24 & 15.2 & 26 \\
w/o region atlas & 11.28 & 6.21 & \best{1.00} & \secbest{1.83} & 12.7 & 27 \\
w/o material prior & 9.41 & \best{2.36} & 0.19 & 2.86 & \secbest{8.6} & 62 \\
w/o window projection & \best{8.33} & \best{2.36} & \best{1.00} & 3.98 & \best{8.2} & \secbest{66} \\
\rowcolor{bestbg}\textbf{\sys (Full)} & \secbest{8.79} & \best{2.36} & \best{1.00} & \best{1.77} & \secbest{8.6} & \best{69} \\
\bottomrule
\end{tabular}%
}
\par\smallskip
{\footnotesize\raggedright \textbf{(c) Interface $\mathcal{I}$ vs. post-hoc stitching.} \emph{Valid Entry}: buildings enterable through original street entrances; \emph{Indoor Reach}: interior-space fraction reachable from original doors; \emph{Cut Windows}: window fraction intersected by slabs/ceilings (both averaged per building); \emph{Facade Damage/Blocked Exit}: buildings with post-hoc facade damage/new exits blocked within 1.5\,m; \emph{Consistency Pass}: indoor--outdoor consistency, jointly checking entry, window preservation, and facade integrity. All values are percentages.\par}
\resizebox{\columnwidth}{!}{%
\setlength{\tabcolsep}{4.2pt}
\renewcommand{\arraystretch}{1.04}
\begin{tabular}{lcccccc}
\toprule
 & \textbf{Valid} & \textbf{Indoor} & \textbf{Cut} & \textbf{Facade} & \textbf{Blocked} & \textbf{Consistency} \\
\textbf{Method} & \textbf{Entry}$\uparrow$ & \textbf{Reach}$\uparrow$ & \textbf{Windows}$\downarrow$ & \textbf{Damage}$\downarrow$ & \textbf{Exit}$\downarrow$ & \textbf{Pass}$\uparrow$ \\
\midrule
Post-hoc Stitching & 0.0\% & 0.0\% & 61.6\% & 80.0\% & 36.0\% & 0.0\% \\
\midrule
w/o Entry Prior & 0.0\% & 0.0\% & \best{0.4\%} & \best{0.0\%} & \best{0.0\%} & 0.0\% \\
w/o Floor-Window Prior & \secbest{98.0\%} & \best{96.4\%} & 61.6\% & \best{0.0\%} & \best{0.0\%} & 3.0\% \\
\rowcolor{bestbg}\textbf{\sys (Full)} & \best{99.0\%} & \secbest{95.7\%} & \best{0.4\%} & \best{0.0\%} & \best{0.0\%} & \best{95.0\%} \\
\bottomrule
\end{tabular}%
}
\end{table}
\begin{figure}[t]
\centering
\includegraphics[width=0.96\columnwidth]{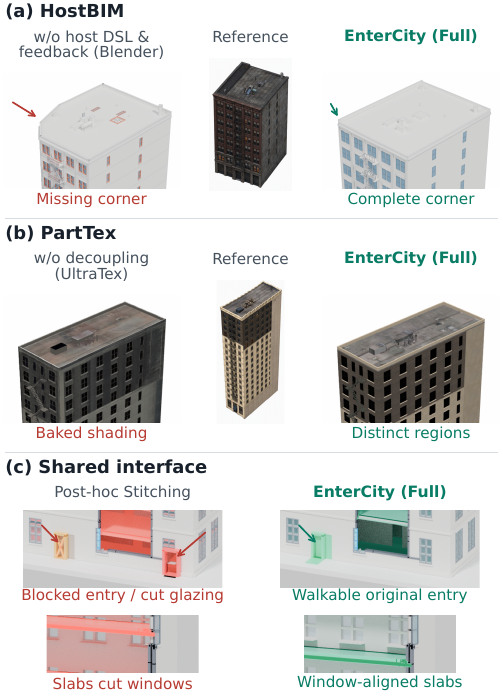}
\vspace{-0.5em}
\caption{\textbf{Core-module qualitative comparisons and ablations.} Reference thumbnails show $I_{\text{ref}}$.
\textbf{(a)}~\hostbim preserves complete footprints and reduces part interpenetration.
\textbf{(b)}~\parttex preserves distinct regional appearances and reduces baked shading.
\textbf{(c)}~The shared interface preserves entry connectivity and window integrity, avoiding structural conflicts from post-hoc stitching.}
\label{fig:ablation}
\end{figure}
\subsection{Core-module comparisons and ablations}
\label{sec:exp_shell_app}
\label{sec:exp_interface}

\paragraph{Host-constrained programmatic shell synthesis (\hostbim)}
In Table~\ref{tab:modules}a, image-only Blender yields substantial interpenetration (0.161), leaves nearly a quarter of openings uncut, and provides only 2/100 walkable entrances. Adding the same input evidence and architectural priors (\emph{w/o host DSL}) improves these results, but interpenetration remains 0.038, with 72/100 valid deliveries and 70/100 walkable entrances. Full \hostbim reduces interpenetration to 0.003 and reaches 100/100 valid deliveries and 99/100 walkable entrances on S100 (\cref{fig:ablation}a), supporting host-constrained programs with compiler feedback over free-form scripting. Without compile feedback, delivery falls to 51/100; removing architectural scale and entry priors reduces plausible floors from 95 to 31 and walkable entrances from 99 to 29.

\begin{samepage}
\paragraph{Structure-preserving decoupled appearance (\parttex)}
On identical shells (Table~\ref{tab:modules}b), removing the region atlas increases the cross-orientation shading gap from 2.36 to 6.21 and color error from 8.79 to 11.28 relative to the full model. The larger brightness gap indicates illumination baked into appearance textures. Removing the material prior lowers the non-metallic glass fraction from 100\% to 19\%. Removing window projection slightly reduces blockwise color error but increases window-variation error from 1.77 to 3.98. These results demonstrate the three modules' complementary roles in improving cross-facade color consistency, correcting physically inconsistent material assignments, and enriching instance-specific window detail (\cref{fig:ablation}b).
\end{samepage}

\paragraph{Shared interface $\mathcal{I}$ vs.\ post-hoc stitching}
Independent generation followed by post-hoc stitching (Table~\ref{tab:modules}c, \cref{fig:ablation}c) disconnects original street entrances, yields a 61.6\% mean cut-window rate, and damages facades or blocks new exits in 80.0\% and 36.0\% of buildings, respectively. Removing the entry prior eliminates valid entry; removing floor--window alignment retains high indoor reachability but raises cut windows to 61.6\%, yielding only a 3.0\% indoor--outdoor consistency pass rate. Our shared interface achieves 99.0\% valid entry and a 95.0\% indoor--outdoor consistency pass rate, with 0.4\% cut windows and no post-hoc facade damage.

\begin{figure}[!t]
\centering
\includegraphics[width=\columnwidth]{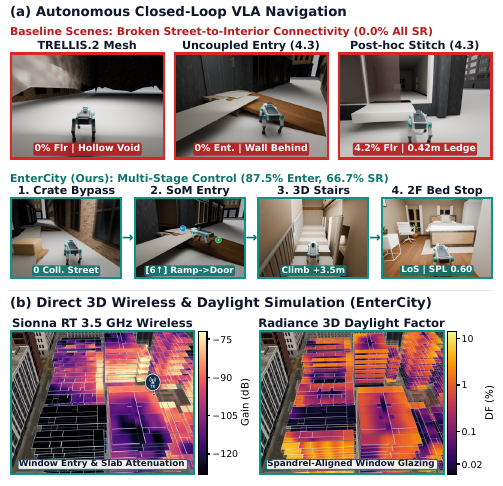}
\vspace{-0.6em}
\caption{\textbf{Embodied navigation and physical simulation in a generated district.}
\textbf{(a)}~Street-to-2F navigation in Habitat-Sim and traversal failures in control scenes.
\textbf{(b)}~Multi-floor wireless propagation in Sionna RT and indoor daylighting in Radiance.}
\label{fig:downstream}
\end{figure}

\begin{table}[!t]
\centering
\caption{\textbf{Autonomous closed-loop VLA navigation} across 24 three-tier routes in Habitat-Sim under a fixed zero-prior \texttt{VLM-SoM} quadruped agent. \emph{Entry/Floor}: target-building footprint entry / target-floor arrival over 24 tasks. \emph{2F SR}: success on eight street-to-2F tasks; \emph{All SR}: success over all 24 tasks. Success requires stopping within target distance/height tolerances with visibility. \emph{SPL} weights success by path efficiency. $^\dagger$Footprint overlap under hovering shells with \textbf{0.0\%} interior floors.}
\label{tab:physics_vla}
\resizebox{\columnwidth}{!}{%
\setlength{\tabcolsep}{2.4pt}
\renewcommand{\arraystretch}{1.03}
\begin{tabular}{lccccc}
\toprule
\textbf{Generated Scene (Fixed VLA Agent)} & \textbf{Entry}$\uparrow$ & \textbf{Floor}$\uparrow$ & \textbf{2F SR}$\uparrow$ & \textbf{All SR}$\uparrow$ & \textbf{SPL}$\uparrow$ \\
\midrule
Exterior-Only Mesh (TRELLIS.2~\cite{xiang2025trellis2}) & 25.0\%$^\dagger$ & 0.0\% & 0.0\% & 0.0\% & 0.000 \\
Uncoupled Interior {\scriptsize(w/o $\mathcal{I}_{\text{entry}}$, \cref{sec:exp_interface})} & 0.0\% & 0.0\% & 0.0\% & 0.0\% & 0.000 \\
Indep.\ Gen.\ + Post-hoc Stitch {\scriptsize(\cref{sec:exp_interface})} & 4.2\% & 4.2\% & 0.0\% & 0.0\% & 0.000 \\
\rowcolor{bestbg}\textbf{\sys (Ours, Shared $\mathcal{I}$)} & \best{87.5\%} & \best{79.2\%} & \best{62.5\%} & \best{66.7\%} & \best{0.408} \\
\bottomrule
\end{tabular}%
}
\end{table}

\subsection{Downstream Embodied VLA and Physical Simulation}
\label{sec:exp_downstream}

\paragraph{Autonomous closed-loop VLA navigation}
We evaluate asset usability through autonomous closed-loop VLA navigation, using the same agent across scenes. In Habitat-Sim~\cite{savva2019habitat}, the \texttt{VLM-SoM} quadruped uses panoramic RGB-D and language instructions for 24 street-to-room, stair-climbing, and cross-building tasks, without manual mesh repair or scene switching (\cref{tab:physics_vla}). On \sys assets, the agent achieves 87.5\% building entry and \textbf{66.7\%} overall task success, demonstrating its ability to execute the tasks on these assets. All controls yield 0\% overall success, with barriers illustrated in \cref{fig:downstream}a: TRELLIS.2 lacks traversable multi-floor interiors; uncoupled layouts misalign doorways; post-hoc stitching blocks entry through height offsets. These controlled comparisons demonstrate that shared interfaces provide connected assets for autonomous street-to-room and multi-floor VLA navigation. Supplementary Material includes navigation videos, larger-scale traversal tests, off-the-shelf VLA integration, and humanoid delivery experiments.

\paragraph{Wireless propagation and daylight simulation}
Adapters integrate the generated district into Sionna RT~\cite{hoydis2022sionna} and Radiance~\cite{ward1994radiance} using real openings, floor structures, and part materials for wireless propagation and daylight simulation across indoor--outdoor boundaries and multiple floors (\cref{fig:downstream}b). The simulations show radio propagation through windows, attenuation across floor slabs, and interior partitions' effects on daylight distribution. See Suppl. Material for details.

\section{Conclusion}
\label{sec:conclusion}

We introduced \sys, an observation-grounded framework for generating structured, enterable multi-floor cities. A shared BIM interface connects urban reconstruction, programmatic shell synthesis, appearance generation, and multi-floor interiors within one coordinate frame. Experiments demonstrate strong visual fidelity and a 95.0\% indoor--outdoor consistency pass rate. The generated assets support autonomous closed-loop VLA navigation and wireless propagation and daylight simulations. \textbf{Limitations:} Our interior generation prioritizes structural coherence and navigational connectivity over habitability and visual diversity. Despite leading GT-referenced visual scores in our comparisons, occluded facades and room layouts are completions consistent with available visual evidence and structural constraints. Observations cannot uniquely determine these structures, and completions may differ from ground truth.

\section*{LLM Usage Statement}
We used OpenAI Codex to assist with language polishing of the manuscript, literature search and review, code debugging, and consistency checks of the final results. We used an open-source 2D image generator and OpenAI's image-generation tool in Codex to generate base-color atlases. The generative models used as components of our research pipeline and evaluation are described in the Method and Experiments sections.

{
    \small
    \bibliographystyle{ieeenat_fullname}
    \bibliography{main}
}

\end{document}